\documentclass[runningheads]{llncs}

\usepackage[T1]{fontenc}
\usepackage{graphicx}
\usepackage{amsmath}
\usepackage{amssymb}
\usepackage{booktabs}
\usepackage{bbding}
\usepackage{pgfplots}
\pgfplotsset{compat=1.17}
\usepackage[hidelinks,breaklinks=true]{hyperref}

\renewcommand{\orcidID}[1]{%
  \IfFileExists{orcid.pdf}{%
    \,\href{https://orcid.org/#1}{\includegraphics[height=1.4ex]{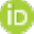}}%
  }{%
    \,\href{https://orcid.org/#1}{\textsuperscript{\scriptsize\textsc{iD}}}%
  }%
}

\begin{document}

\title{Asymmetric Gradient Boosting for Carbon Forecasting and Deadline-Aware Green-Window Scheduling}
\titlerunning{Asymmetric Gradient Boosting and Deadline-Aware Scheduling}

\author{Nikolaos Vatopoulos\textsuperscript{(\Envelope)}\orcidID{0009-0008-7602-3934}
\and Dimitrios Thanasoulias\orcidID{0009-0005-1463-1713}}
\authorrunning{N. Vatopoulos and D. Thanasoulias}

\institute{University of Thessaly, Volos, Greece\\
\email{nvatopoulos@uth.gr}, \email{dthanasoulias@uth.gr}}

\maketitle

\begin{abstract}
Standard grid-computing baselines rarely couple environmental forecasts with resource allocation: first-come-first-served (FCFS) scheduling disregards carbon signals, while direct carbon-footprint (CFP) regression ignores the physical link between energy and emissions. We present \textit{GreenGuardian}, a two-stage system for the GreenDIGIT ECML-PKDD 2026 Challenge: an asymmetric LightGBM forecaster trained on a pseudo-Huber surrogate objective with the number of boosting rounds chosen by validation symmetric mean absolute percentage error (sMAPE), paired with physical carbon interpolation, and a \textit{GreenWindowScheduler} combining a multi-resource capacity ledger with a slack-bounded Deadline Guard. On Task A, our forecaster improves ScoreTA from 0.765 to \textbf{0.644}; an ablation of three components shows each contributes, with carbon interpolation the largest single factor. On Task B (Nov.\ 2025--Mar.\ 2026, 28,662 jobs) against the carbon-blind FCFS reference, using the challenge's offline signal table, \textit{GreenGuardian} reduces carbon by \textbf{89.9\%} and energy by \textbf{89.1\%}, with unchanged makespan, \textbf{100.0\%} deadline compliance, and a final score of \textbf{0.732}. Overall, \textit{GreenGuardian} achieved \textbf{first place} on the official competition leaderboard. The retained carbon factorizes exactly into retained energy times the change in effective intensity, and we report that split rather than the aggregate alone. Code, data preparation, and the commands and score files for every reported run are public.

\end{abstract}

\section{Background}
Digital research infrastructures contribute a growing share of global greenhouse gas emissions. The GreenDIGIT project~\cite{greendigit} addresses this through data-driven accounting, centered on the Environmental Impact Metric Publication System (EIMPS), which unifies sustainability metrics from heterogeneous Grid/\allowbreak Cloud/\allowbreak Network environments into standardized time series. The  GreenDIGIT ECML-PKDD 2026 Challenge builds on EIMPS data: forecasting site-level energy and carbon footprint (CFP, Task~A) to drive sustainability-aware scheduling (Task~B).

\subsubsection{Competition Goals.}
The tasks form a forecast-then-act pipeline. \textbf{Task~A}: for each site and 15-minute origin, predict total energy (\texttt{energy\_wh}) and carbon footprint (\texttt{cfp\_g}) at 1-hour ($h{=}4$ steps) and 24-hour ($h{=}96$ steps) horizons, plus two per-bucket classification subtasks---A.1 flags invalid signals, A.2 flags peak (anomalously high-usage) events. \textbf{Task~B}: a discrete-event simulator replays a real job trace, and the scheduler decides \emph{when} and \emph{where} each job runs from a per-bucket energy and carbon signal table, minimizing energy and carbon while meeting deadlines, measured against a carbon-blind First-Come-First-Served (FCFS) reference. The stages are linked in principle: a scheduler can shift load only as far as the signals driving it are reliable.

\subsubsection{Data.}
Task~A aggregates site metrics into 15-minute buckets (\texttt{bucket\_15m}): sample counts (\texttt{records}), \texttt{energy\_wh} (Wh), and \texttt{cfp\_g} (gCO\textsubscript{2}eq); the raw feed adds aggregate compute \texttt{work} and core counts (\texttt{ncores}), used for per-core normalization. Three production sites span $\sim$3.7 months each, the same 113-day window Task~B replays, at 85--90\% continuity. The official split trains on buckets at or before 2026-02-18T14:00:00Z and tests on later ones, so any feature exposing a future value constitutes leakage.

\subsubsection{What the Task B Trace Permits.}
Four properties of the released trace bound what any scheduler can do. Every job carries a site whitelist of cardinality one, so work cannot be routed between sites. Every job has \texttt{cpu\_minutes} equal to 15, so no job can be shortened or lengthened. Every job has exactly 24\,h of deadline slack. Every job is normal priority; the trace contains no EXPRESS jobs, although the simulator supports them. The only decision available is therefore \emph{when} a job starts, and every reported gain is temporal.

\subsubsection{Baseline Weaknesses.}
The Task~A reference forecasts \texttt{cfp\_g} independently of \texttt{energy\_wh} by looking up stored training values---the same slot a day or an hour earlier, else the last training row, else a series or global mean---with no model of their coupling and no variance reduction. On Task~B, FCFS ignores carbon entirely, while the \texttt{greedy\_carbon} baseline checks only instantaneous slot occupancy under a static hold threshold, so independently deferred jobs can converge on and exhaust the same low-carbon interval. \textit{GreenGuardian} addresses both through leakage-controlled forecast features and deterministic capacity accounting.

\section{Methodology}

\subsection{Task A: Asymmetric Forecasting and Physical Carbon Interpolation}
We train direct (non-recursive) LightGBM regressors~\cite{lightgbm}---one per target and horizon, each a bagged ensemble of three seeds, so twelve boosters in total---to avoid compounding recursive error. Features combine cyclical time encodings, causal lags at $\{1,2,4,8,16,96,192,672\}$ observed rows, which on these gapped series are offsets in rows rather than fixed time offsets, rolling moments on \emph{shifted} series (3h mean for energy, carbon and cores with a 3h std for energy; 24h mean and std, plus $q_{95}$ for energy), per-core normalized signals (\texttt{energy\_per\_core}, \texttt{cfp\_per\_core}, \texttt{work\_per\_core}), and momentum differences ($\mathrm{lag}_1{-}\mathrm{lag}_4$, $\mathrm{lag}_4{-}\mathrm{lag}_{96}$); no bucket sees its own future value. Leakage control is structural rather than procedural: prediction rows are assembled with a backward-only as-of merge, so a value recorded after the forecast origin cannot attach to a row, and every rolling statistic is computed on an already-shifted series. The direct targets are shifted by rows in the same way, so at $h{=}96$, 56\% of training rows are supervised on a target that is not exactly 24\,h ahead, which is one plausible contributor to the weaker 24h result and which we have not tested; no test row draws on a value later than its origin.

Squared error is symmetric, whereas under- and over-forecasting carry asymmetric downstream costs: an under-forecast makes a high-carbon bucket appear clean and the scheduler dispatches into it, while an over-forecast costs only a missed opportunity. We therefore train on a surrogate rather than on sMAPE itself. Let $e=\hat{y}-y$ in $\log(1+x)$ space, $u=e/\delta$ ($\delta=0.18$), and $a(e)=1.06$ if $e<0$, else $0.94$. The surrogate's gradient and curvature term are
\begin{equation}
\label{eq:pseudo_huber}
g(e) = a(e)\,\frac{e}{\sqrt{1+u^{2}}}, \qquad
h(e) = \max\!\left(a(e)\,(1+u^{2})^{-3/2},\, 0.08\right),
\end{equation}
a smooth pseudo-Huber approximation to Huber's robust loss~\cite{huber} biased against under-prediction; the floor of 0.08 is a numerical guard for boosting stability rather than part of the exact second derivative. The surrogate is not mathematically consistent with sMAPE; the number of boosting rounds is chosen by early stopping on true sMAPE in original space over the last ten days before the cutoff, contiguous and forward in time rather than sampled at random, after which each model is refit on all pre-cutoff data at the selected iteration. The 3-seed bagging reduces variance; a seasonal (day-of-week/\allowbreak hour/\allowbreak minute) median is kept as a fallback for series too short to train on, and is not triggered on this data. Energy forecasts are blended with persistence at the forecast origin $t_0$ before use: $\widehat{\mathrm{energy}}_{s,t}=0.95\,\widehat{\mathrm{energy}}^{\mathrm{ML}}_{s,t}+0.05\,\mathrm{energy}_{s,t_0}$ at 1h and $0.65\,\widehat{\mathrm{energy}}^{\mathrm{ML}}_{s,t}+0.35\,\mathrm{energy}_{s,t_0}$ at 24h, the weight on persistence rising with the horizon.

Rather than trusting an independent \texttt{cfp\_g} regressor, we exploit the energy-carbon coupling. For site $s$ and origin $t_0$, let $r_{s,t_0}=\mathrm{clip}\!\left(\mathrm{cfp}_{s,t_0}/\mathrm{energy}_{s,t_0},\,0,\,10\right)$ gCO\textsubscript{2}eq/Wh be the emission ratio observed at the origin bucket, with the per-site training median $R_s=\operatorname{median}_{t\in\mathrm{train}}(\mathrm{cfp}_{s,t}/\mathrm{energy}_{s,t})$, and then a global training median, as fallbacks when the origin observation is missing or zero. The final forecast is
\begin{equation}
\label{eq:carbon_interpolation}
\widehat{\mathrm{cfp}}_{s,t} = \lambda \, \widehat{\mathrm{cfp}}^{\mathrm{ML}}_{s,t} + (1-\lambda)\, r_{s,t_0} \, \widehat{\mathrm{energy}}_{s,t},
\end{equation}
with $\lambda=0.18$ (1h) and $\lambda=0.12$ (24h), shrinking toward the physical estimate as horizon-induced variance grows. At both horizons the physical term carries most of the weight, 82\% and 88\% respectively, and it consumes the blended energy above, so the carbon forecast inherits the same anchoring. The ratio is carried forward from the most recent observation rather than held fixed, which is what makes the construction strongest at the shortest horizon.

\subsection{Task A: Detection and Peak Thresholding}
Signal-validity scores blend site ($\rho_s$), quarter-hour-of-day ($\rho_q$, 96 daily 15-minute slots), and global ($\bar\rho$) rates as $p_{\mathrm{valid}}=(\rho_s+8\rho_q+\bar\rho)/10$, weighting the quarter-hour rate most heavily. All three rates are estimated on pre-cutoff data; the test row's own observed values are never read. Peak events use a per-site 95th-percentile threshold $\theta_s$ and anomaly score $\mathrm{clip}\!\left(r/(1+r),0,1\right)$ with $r=\max(\widehat{\mathrm{energy}},\widehat{\mathrm{cfp}})/\theta_s$, computed from our own Task~A predictions. Two thresholds govern deployment: the $F_1$-optimal $\tau_{F_1}=\arg\max_\tau F_1(\tau)$ on training data, and the deployed $\tau^*=\max\!\left(0.01,\,\min(\tau_{F_1}-0.05,\,0.20)\right)$, shifted toward recall to reduce false negatives. On this data $\tau_{F_1}=0.425$ and the 0.20 cap binds, so the deployed threshold is 0.20, and $\tau_{F_1}$ is fitted on a lag-persistence proxy of the score rather than on model predictions. Since $\theta_s$ is a training percentile, peaks are 5\% of training buckets by construction but 12.7\% of the test window.

\subsection{Task B: GreenWindowScheduler}
Each tick, the scheduler receives the pending queue (deadlines, priorities, site whitelists), a registry of site slot/core/memory capacities, and a per-bucket energy and carbon signal table; it returns a site and dispatch time per ready job. The core idea is to hold a job until a low-carbon window~\cite{carbonaware,greencomputing} while preserving feasibility and deadlines. Jobs are processed earliest-deadline-first (EDF)~\cite{edf}, EXPRESS priority tie-broken forward, with hold horizon $H_j=\min(H_{\max},\,0.95(d_j-t))$, $H_{\max}=72$\,h, which is inert on this trace since every job carries 24\,h of slack. In the evaluation WMS, $d_j$ is the latest allowed \emph{dispatch start}, so $(d_j-t)$ is exactly the allowable hold window; where deadlines bound \emph{completion}, the guard must instead measure from the current time and subtract expected runtime and dispatch latency, $H_j=\max\!\left(0,\,\min(H_{\max},\,d_j-t-\hat{r}_j-\ell_j-\epsilon)\right)$. Low-slack and EXPRESS jobs bypass the search and dispatch immediately at their whitelisted site. No EXPRESS job occurs on this trace, and the low-slack branch fires only for jobs arriving within minutes of the evaluation end: three times in the truncated run and not at all in the published one. When a low-slack job finds no immediate capacity, the fallback search extends one hour past its slack bound, so the guard is not an unconditional deadline guarantee: on a synthetic job with five minutes of slack it dispatches ten minutes late. Every job in this trace carries 24\,h of slack and the published run misses no deadline, so the 100\% compliance we report is an empirical outcome on this workload rather than a property of the algorithm.

Unlike \texttt{greedy\_carbon}'s instantaneous check, a forward reservation ledger over 15-minute buckets tracks slots, cores, and memory: admission to every bucket $b$ a job would span at site $s$ requires $|J_{b,s}|+1\leq S^s_{\max}$, $\sum_{j' \in b,s} c_{j'}+c_j\leq C^s_{\max}$, and $\sum_{j' \in b,s} m_{j'}+m_j\leq M^s_{\max}$ before a hold is committed, preventing deferred jobs from exhausting the same low-carbon bucket. The constraint binds throughout. Since every job is pinned to one site, the relevant comparison is per site: median core requests of 5{,}408, 12{,}564 and 33{,}216 against limits of 111{,}648, 151{,}872 and 385{,}920 admit twenty, twelve and eleven jobs per bucket, so the largest site is the most restrictive rather than the least. A ceiling of that size is low relative to the concentration the objective favors, and the ledger is what spreads dispatches across a window rather than collapsing them into the single cheapest bucket. In the published run the median dispatch bucket sits at 97.9\% of its core capacity, 64\% of dispatch buckets could not admit another median job, and 83\% of jobs land in such a bucket.

Candidate windows are evaluated against a cached signal table. In the offline evaluation this is the challenge's per-bucket table, whose entries are the observed site readings; the client delivers the buckets at $t$, $t{+}1$\,h and $t{+}24$\,h on every tick, and the simulator charges each job from the same table. Since the hold horizon never exceeds $0.95\times24$\,h, the search window is covered by exact realized values, which is why we report the offline result as an oracle upper bound. The scheduler also pre-loads our Task~A forecast file at initialization; disabling it leaves the evaluation and the dispatch log byte-identical, so it does not affect the reported run. A window is accepted only if the relative carbon gain $\Delta_c=(c_{\mathrm{now}}-c_{\mathrm{future}})/c_{\mathrm{now}}$ exceeds $\theta_0+\min(\theta_{\mathrm{cap}}, k\cdot H_{\mathrm{hold}})$ with $\theta_0=\theta_{\mathrm{cap}}=0.01$, $k=0.001\,\mathrm{h}^{-1}$ (1\% minimum, capped at 2\%), while the relative energy penalty $\Delta_e=(e_{\mathrm{future}}-e_{\mathrm{now}})/e_{\mathrm{now}}$ stays below 10\%. Candidates are ranked by the weighted sum $w_c\,c + w_e\,e$ on raw signal magnitudes, with $(w_c,w_e)=(0.80,0.20)$ under the carbon objective, the primary objective a submission declares to the evaluator. The energy declaration ranks on energy alone, and the makespan declaration uses $(0.60,0.40)$ with a 20\% gain floor and a 2\,h hold cap; deadlines are protected by the slack guard rather than by the ranking. We also evaluated a variant ranking on per-site mean-normalized signals, $\tilde{c}=c/\bar{c}_s$ and $\tilde{e}=e/\bar{e}_s$, which on the truncated window scores 0.7330 against 0.7332 for the submitted raw ranking; it moves the dispatch time of 901 jobs, about 3\%, and changes the score by 0.0002. In live API mode the cache instead holds only Task~A bundles issued at or before the tick, so the search terminates at $t{+}24$\,h and $H_{\max}$ is a nominal ceiling; the headline results below use the offline table for reproducibility.

\section{Results}

\subsubsection{Evaluation Metrics.}
Forecast accuracy uses $\mathrm{sMAPE} = \frac{1}{n}\sum_{i}|\hat{y}_i - y_i|/\big((|y_i| + |\hat{y}_i|)/2\big)$. Per horizon, $S(A)_h = \tfrac{1}{2}\mathrm{sMAPE}^{\mathrm{energy}}_h + \tfrac{1}{2}\mathrm{sMAPE}^{\mathrm{cfp}}_h$; for the auxiliary subtasks, $S(A.k) = 1 - \tfrac{1}{2}(\mathrm{AUROC}_k + F_{1,k})$; and $\mathrm{ScoreTA} = 0.70\cdot\tfrac{1}{2}(S(A)_{1\mathrm{h}} + S(A)_{24\mathrm{h}}) + 0.15\,S(A.1) + 0.15\,S(A.2)$, for which \emph{lower is better}. For Task~B, each objective $x\in\{\text{energy},\text{carbon},\text{makespan}\}$ gives $\Delta_x=(b_x-s_x)/b_x$ (baseline $b_x$, submission $s_x$; positive is better), combined as $\mathrm{Pareto} = 1 - \tfrac{1}{3}\sum_x (1-\Delta_x)$ and $\mathrm{Score} = \mathrm{Pareto} + 0.15\max(0,\Delta_{\mathrm{declared}}) - P_{\mathrm{deadline}}$, where $P_{\mathrm{deadline}}$ is half the fraction of jobs that miss their deadline, for which \emph{higher is better}. The conventions are opposite, so ScoreTA 0.644 versus the baseline's 0.765 is an improvement, while the Task~B 0.732 is on the higher-is-better scale.

\begin{table}[t]
\centering
\small
\caption{Final results versus official baselines.}
\label{tab:results}
\begin{tabular}{lr}
\toprule
\multicolumn{2}{c}{\textbf{Task A -- Forecasting}} \\
\midrule
ScoreTA -- baseline & 0.765 \\
ScoreTA -- GreenGuardian & \textbf{0.644} \\
Forecast component, 0.70 weight -- baseline / ours & 0.765 / \textbf{0.546} \\
$S(A)_{1\mathrm{h}}$ (Energy / CFP sMAPE) & 0.718 (0.682 / 0.755) \\
$S(A)_{24\mathrm{h}}$ (Energy / CFP sMAPE) & 0.841 (0.759 / 0.922) \\
A.1 Signal Quality (AUROC / $F_1$) & 0.573 / 0.999 \\
A.1 prevalence / invalid recall & 99.88\% / 0.000 \\
A.1 macro-$F_1$ / balanced acc. & 0.500 / 0.500 \\
A.2 Peak Detection (AUROC / $F_1$) & 0.797 / 0.321 \\
Detection scores $S(A.1)$ / $S(A.2)$ & 0.214 / 0.441 \\
\midrule
\multicolumn{2}{c}{\textbf{Task B -- Scheduling (vs.\ FCFS, Nov.\ 2025--Mar.\ 2026)}} \\
\midrule
Jobs simulated / dispatched & 28{,}662 / 28{,}662 \\
Deadline hit rate (offline) & \textbf{100.0\%} \\
Total carbon -- FCFS & 3{,}127{,}038.2 gCO\textsubscript{2}eq \\
Total carbon -- GreenGuardian & \textbf{314{,}547.8 gCO\textsubscript{2}eq} (-89.9\%) \\
Total energy -- FCFS & 7{,}279.4 kWh \\
Total energy -- GreenGuardian & \textbf{791.8 kWh} (-89.1\%) \\
Mean charged energy per job -- FCFS / ours & 253.97 / \textbf{27.63} Wh \\
Carbon retained $=$ energy $\times$ intensity & $0.1006 = 0.1088 \times 0.9248$ \\
Makespan change & $+0.0\%$ \\
Pareto / bonus / penalty & 0.597 / 0.135 / 0.000 \\
Final score -- offline (headline) & \textbf{0.732} \\
Live-API run (304 jobs, 1 day) & 0.500 \\
\textbf{Official competition ranking} & \textbf{1st place} \\
\bottomrule
\end{tabular}
\end{table}

Table~\ref{tab:results} reports all scores; the four detection components make ScoreTA reconstructable. Forecasting shows the expected sMAPE degradation from 1h to 24h, and carbon sMAPE exceeds energy sMAPE at both horizons with and without Eq.~\eqref{eq:carbon_interpolation}; the interpolation narrows the gap, and does so mainly at 1h.

\subsubsection{Ablation.}
Table~\ref{tab:ablation} removes one component at a time, holding everything else fixed. Each removal degrades ScoreTA. Carbon interpolation is the largest single contributor; because it touches only the carbon head, it leaves both energy sMAPEs bit-identical and moves 1h carbon sMAPE from 0.7545 to 0.7770, which is where the mechanism predicts the effect should appear.

\begin{table}[t]
\centering
\small
\caption{Task A ablation. Each row is a single-line change to the forecaster with everything else held fixed: the asymmetry coefficient set to one, the carbon blend weight set to one, and the seed list reduced to a single entry. A.2 moves with the forecasts, since its scores are derived from them. Lower is better.}
\label{tab:ablation}
\begin{tabular}{lrrr}
\toprule
Variant & ScoreTA & $S(A)_{1\mathrm{h}}$ & $S(A)_{24\mathrm{h}}$ \\
\midrule
\textit{GreenGuardian}, full & \textbf{0.6439} & 0.7184 & 0.8408 \\
Symmetric loss ($a(e)\equiv 1$) & 0.6461 & 0.7214 & 0.8451 \\
No carbon interpolation ($\lambda=1$) & 0.6508 & 0.7296 & 0.8423 \\
Single seed, no ensemble & 0.6447 & 0.7190 & 0.8423 \\
\bottomrule
\end{tabular}
\end{table}

\subsubsection{The A.1 Subtask and What It Measures.}
On the A.1 test window ($N{=}5{,}902$), valid buckets are 99.88\% (5{,}895) against 7 invalid; the deployed detector labels every bucket valid (TP${}=5{,}895$, FP${}=7$, TN${}={}$FN${}=0$), so invalid-class recall is 0.000 and macro-$F_1$ and balanced accuracy are both 0.500---chance level. The headline $F_1$ of 0.999 is a prevalence artifact, consistent with the modest AUROC (0.573). With $F_1$ computed on the valid class, no threshold on our scores separates an invalid bucket from the valid ones---the seven invalid rows score between 0.981 and 0.999 against a minimum of 0.972---so for this detector abstention is metric-optimal.

The reference baseline scores AUROC 1.000 and $F_1$ 1.000 on both A.1 and A.2. It reaches those values by evaluating the label functions directly on each test row's own observed values---\texttt{records}, \texttt{energy\_wh} and \texttt{cfp\_g} for A.1, and \texttt{energy\_wh} and \texttt{cfp\_g} for A.2---the quantities being classified. Signal validity is a deterministic function of the row, so the subtask is trivial for any method that holds it. Our submission predicts validity from pre-cutoff rates, site identity and quarter-hour-of-day alone; together the two subtasks cost 0.098 of ScoreTA, 0.032 from A.1 and 0.066 from A.2. The comparison therefore decomposes: our forecast term is $0.70\cdot\tfrac{1}{2}(S(A)_{1\mathrm{h}}+S(A)_{24\mathrm{h}})=0.546$ against the baseline's 0.765, and we concede 0.098 on two subtasks where the baseline scores perfectly, for a net margin of 0.121. A.2 reaches AUROC 0.797 at $F_1$ 0.321, the price of the recall-oriented threshold.

\subsubsection{Makespan.}
The evaluator's makespan total is the sum of per-job runtimes, and every job in this trace runs exactly 15 minutes, so the quantity equals $15\times$ jobs dispatched and is invariant to when jobs run. It moves only when jobs are left undispatched, which happens in the truncated and live runs and perversely rewards them: about 0.0002 of the 0.0014 by which the truncated run outscores the published one comes from that term. We report makespan unchanged rather than claiming it as a result. FCFS defers nothing, so it misses a deadline only if capacity forces it; our own 100.0\% rate shows that deferral caused no feasibility regression.

\subsubsection{Attribution.}
With whitelist cardinality one on all 28{,}662 jobs, no scheduler can re-route work spatially, and all gains are temporal. Under the simulator's time-indexed accounting, a job is charged the site energy and carbon of its dispatch bucket scaled by duration; with \texttt{cpu\_minutes} fixed at 15 the scale factor is exactly one, so each job is charged the site's whole bucket value at the moment of dispatch. Writing $\eta$ for the fraction of baseline energy retained and $\iota$ for the ratio of effective carbon intensities (total carbon over total energy), the fraction of baseline carbon retained is exactly $\eta\iota$ by construction: here $0.1006 = 0.1088 \times 0.9248$. Almost all of the 89.9\% carbon reduction is the energy channel: energy alone accounts for 89.1 percentage points, and the 7.5\% improvement in effective intensity adds the remaining 0.8.\footnote{Twenty-four of the 28{,}662 dispatches land in buckets outside the signal table's coverage and are charged the simulator's flat fallback of 1000\,Wh and 200\,gCO\textsubscript{2}eq, or 1.53\% of our reported carbon and 3.03\% of our reported energy; twenty of them are the tail jobs discussed under Reproducibility and the other four are mid-window gap buckets. The truncated-window run carries four such rows, 0.26\% of its carbon, and puts the intensity channel at 6.3\%. In both runs the fallback lands on our own totals rather than the baseline's, so the reported reductions are conservative.}

\begin{figure}[t]
\centering
\begin{tikzpicture}
\begin{axis}[
  width=0.92\linewidth, height=4.6cm,
  xlabel={Hour of day (UTC)}, ylabel={Jobs dispatched},
  xmin=0, xmax=23, ymin=0, ymax=3000,
  xtick={0,3,6,9,12,15,18,21,23},
  ytick={0,1000,2000,3000},
  legend style={at={(0.5,1.03)}, anchor=south, legend columns=2, draw=none, font=\footnotesize},
  tick label style={font=\footnotesize},
  label style={font=\footnotesize},
  grid=major, grid style={gray!20},
]
\addplot[thick, black] coordinates {
(0,2288)(1,1896)(2,1580)(3,1553)(4,1138)(5,1046)(6,760)(7,620)(8,673)(9,712)
(10,1076)(11,866)(12,512)(13,544)(14,621)(15,870)(16,601)(17,816)(18,1030)
(19,1012)(20,1206)(21,1785)(22,2736)(23,2721)};
\addlegendentry{GreenGuardian}
\addplot[thick, gray, dashed] coordinates {
(0,1057)(1,1130)(2,1152)(3,1168)(4,1191)(5,1188)(6,1214)(7,1237)(8,1250)(9,1254)
(10,1232)(11,1213)(12,1207)(13,1224)(14,1232)(15,1246)(16,1214)(17,1222)(18,1208)
(19,1203)(20,1205)(21,1177)(22,1186)(23,1052)};
\addlegendentry{FCFS}
\end{axis}
\end{tikzpicture}
\caption{Dispatch distribution by hour of day, counted over the full simulation window. Site energy consumption peaks between 10:00 and 12:00 UTC, where our dispatch count is low.}
\label{fig:dispatch}
\end{figure}
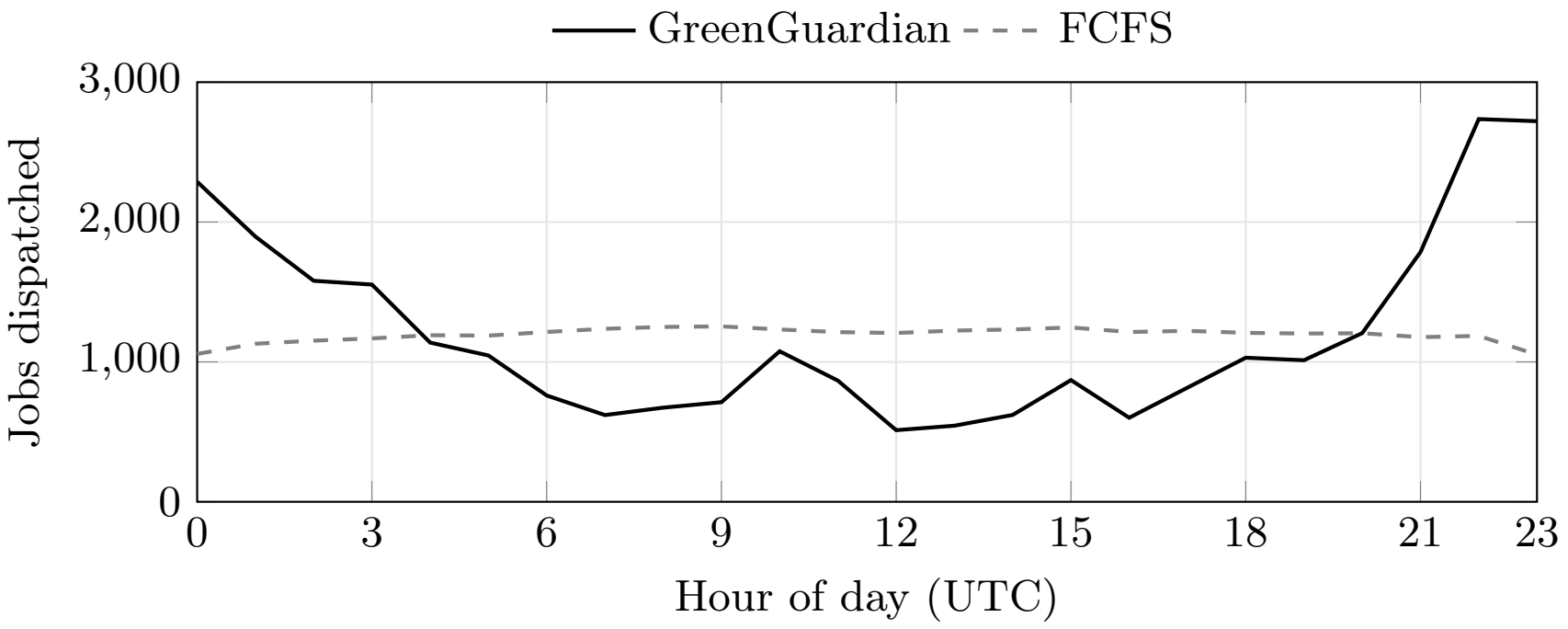

The energy channel is large because per-bucket readings are heavily right-skewed. Site medians lie between 141 and 165\,Wh against means of 236 to 258\,Wh, and the largest bucket exceeds the median by a factor of 35 to 126. FCFS dispatches on arrival and charges 253.97\,Wh per job, close to the mean and near the 68th percentile of the bucket distribution, which is what sampling without regard to bucket value produces. \textit{GreenGuardian} charges 27.63\,Wh per job; the 10th-percentile bucket lies between 17 and 25\,Wh, so the average dispatch falls between the eleventh and fourteenth percentile of the distribution. Figure~\ref{fig:dispatch} shows the corresponding shift: FCFS inherits the arrival distribution and is close to flat, while our dispatches vacate the middle of the day and concentrate between 21:00 and 04:00 UTC, in antiphase with the sites' own consumption, which peaks between 10:00 and 12:00 UTC.

\subsubsection{Live Forecast Service.}
The headline run uses the challenge's offline signal table, which admits lookups whose forecast origins postdate the tick; we report it as an offline, oracle-style scheduling result rather than a live-forecast result. Run instead against a streaming Task~A service over the challenge's \texttt{POST /forecast} contract, with a freshly computed FCFS baseline and both sides charged the forecast service's per-bucket predictions rather than the observed readings, the same scheduler reduces charged carbon by 62.2\% and charged energy by 60.0\% over one day and 304 jobs, dispatching 302 of them, for Pareto 0.410, declaration bonus 0.093, deadline penalty 0.003 and a final score of 0.4997.\footnote{Three of the baseline's 304 dispatches occur before any forecast bundle covers the current bucket, since the service returns only the 1h and 24h horizons, and are charged the flat fallback. Our scheduler defers those jobs past the cold start, so its own dispatches are unaffected. Substituting the offline table's values for those three buckets gives 60.8\% carbon and 59.7\% energy at a final score of 0.4917. We report the run as measured and note the bias.} Because the scheduler minimizes the same predictions it is then charged with, part of that gain is guaranteed by construction; re-scoring both sides against the observed readings leaves reductions of about 46.5\% in both carbon and energy, an upper bound because six of our dispatch buckets have no observed reading. Because that run differs from the full offline run in both period and workload, it is evidence of operational compatibility rather than a controlled estimate of the value of additional forecast reach. The service in this configuration serves the reference forecaster: the challenge API exposes only the baseline model, and our Task~A pipeline emits submission files rather than implementing the forecast contract, so the two stages are reported independently rather than as a coupled pipeline.

\subsubsection{Tolerance to Forecast Error.}
We attribute the tolerance to high sMAPE (0.718--0.841) to grid intensity spanning two orders of magnitude (22.34--3{,}000.00\,gCO\textsubscript{2}/kWh, the upper value a cap reached by 378 buckets; mean 388.18, std 506.53), so the hold logic needs only a coarse peak-versus-valley ordering. That reading is consistent with the results but is not measured here; rank correlation between predicted and realized bucket ordering, or oracle regret, would test it directly.

\subsubsection{Reproducibility.}
All reported scores were regenerated from a clean checkout in an environment built from a pinned dependency lock, and match to the full precision written by the evaluators. The three ablation variants are single-line modifications of the forecaster, described in the caption of Table~\ref{tab:ablation}, rather than shipped code paths. Source, submission artifacts, and the commands and score files for every reported run are available at \url{https://github.com/GreenGuardianProject/greenguardian}. The published Task~B run dispatches all 28{,}662 jobs; the scheduler reads the evaluation end from the environment and never holds past it, so truncating the simulation window at the last job arrival leaves twenty held jobs undispatched and scores 0.7332 instead of 0.7318. Both runs are included.

\section{Conclusions}
With every job pinned to a single site, \textit{GreenGuardian}'s reductions are attributable to temporal shifting under the simulator's time-indexed cost model. Because that model charges each job its dispatch bucket's whole reading, and because those readings are heavily right-skewed, moving work into the cheapest buckets accounts for almost all of the reduction, with the scheduler's carbon-weighted ranking contributing the remainder through the intensity channel. Reporting that split matters: the aggregate percentage alone would attribute to carbon-aware routing an effect that is mostly a property of when the sites are quiet. The headline result is an offline scheduling outcome, since it draws on the challenge's per-bucket signal table rather than live forecasts; a one-day run against a streaming Task~A service confirms the same scheduler runs against live forecasts, though that run's savings are charged against the forecasts themselves.

On the forecasting side, the ablation supports each of the three components tested, and the largest single contribution comes from declining to predict carbon independently of energy. The weakest result is carbon sMAPE at 24h, and the interpolation barely moves it, from 0.9253 to 0.9225, so improving it will take more than a better ratio estimate. Measuring the peak-versus-valley ordering directly, quantifying the value of additional forecast reach under a matched workload, coupling the two stages end to end through the forecast contract, re-indexing the direct targets on time rather than on observed rows, and validating on traces that permit spatial routing remain future work.

\begin{credits}
\subsubsection{\ackname}
This work was supported by the GreenDIGIT project, funded by the European Union's Horizon Europe research and innovation programme under Grant Agreement No. 101131207.

\subsubsection{Use of Generative AI.}
Generative AI tools were used to help collect and condense background material and to assist with drafting and editing parts of the manuscript. All experiments, results and analyses were produced and verified by the authors, who take full responsibility for the content of this article.

\subsubsection{\discintname}
The authors have no competing interests to declare that are relevant to the content of this article.
\end{credits}

\end{document}